\documentclass[lettersize,journal]{IEEEtran}
\usepackage{amsmath,amsfonts}
\usepackage{algorithmic}
\usepackage{algorithm}
\usepackage{array}
\usepackage[caption=false,font=normalsize,labelfont=sf,textfont=sf]{subfig}
\usepackage{textcomp}
\usepackage{stfloats}
\usepackage{url}
\usepackage{verbatim}
\usepackage{graphicx}
\usepackage{cite}
\usepackage{threeparttable}
\usepackage{xcolor}
\definecolor{linkblue}{RGB}{0,51,153}
\definecolor{citegreen}{RGB}{0,110,60}
\usepackage[colorlinks=true, linkcolor=linkblue, citecolor=citegreen, urlcolor=linkblue]{hyperref}

\newcommand{\orcid}[1]{\href{https://orcid.org/#1}{\includegraphics[width=10pt]{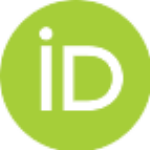}}}

\usepackage{xcolor}
\usepackage{cite} 
\usepackage{booktabs}
\usepackage{tabularx}
\usepackage{amsmath,lipsum}
\usepackage{booktabs}
\usepackage{hyperref}

\newcommand{\mypm}{\mathbin{\smash{%
\raisebox{0.35ex}{%
            $\underset{\raisebox{0.5ex}{$\smash -$}}{\smash+}$%
            }%
        }%
    }%
}

\begin{document}

\title{Teaching Robots to Grasp Unknown Objects \\ using Foundation Models and Quality-Diversity Algorithms}

\author{Alessandro Tarsi$^\text{\orcid{0009-0001-7363-8289}}$, Mohamed Amine Marnissi$^\text{\orcid{0009-0006-3647-068X}}$, Mahdi Khoramshahi $^\text{\orcid{0000-0001-9470-2561}}$, Stephane Doncieux $^\text{\orcid{0000-0003-1541-054X}}$
\thanks{The authors are with the Institut des Systèmes Intelligents et de Robotique (ISIR), Sorbonne Université, Paris 75005, France (email: tarsi@isir.upmc.fr; marnissi@isir.upmc.fr; khoramshahi@isir.upmc.fr; doncieux@isir.upmc.fr).}}



\maketitle

\begin{abstract}
Grasping novel objects typically requires large training datasets, careful tuning, and expert knowledge. We present a modular architecture that learns to grasp a previously unseen object autonomously, from a single stereo image pair and a text prompt, in about six minutes. Once a novel object is placed in front of the robot, the system leverages foundation models and
quality-diversity algorithms to learn to grasp it. Foundation models handle perception: SAM 3 segments the target object, SAM 3D reconstructs its mesh, and SAM-6D estimates its pose. For grasp generation, we introduce QD-Grasp 2, a quality-diversity algorithm that generates a large, diverse set of high-quality grasps in simulation. The object’s mesh, the object templates for coarse pose estimation and the grasp candidates are generated offline. At inference, the system estimates the object pose, ranks the candidate grasps, and computes and executes the best collision-free grasp trajectory. The proposed approach was tested on 30 objects and achieved a success rate of $92.8\%$. Source code and videos are available at the project page: \href{https://aletarsi.github.io/grasp_unknown_objects/}{https://aletarsi.github.io/grasp\_unknown\_objects}.
\end{abstract}

\begin{IEEEkeywords}
grasping unknown objects, foundation models, quality-diversity, grasp synthesis.
\end{IEEEkeywords}

\section{Introduction}

\begin{figure}[t]
    \centering   
    \includegraphics[width=0.45\textwidth]{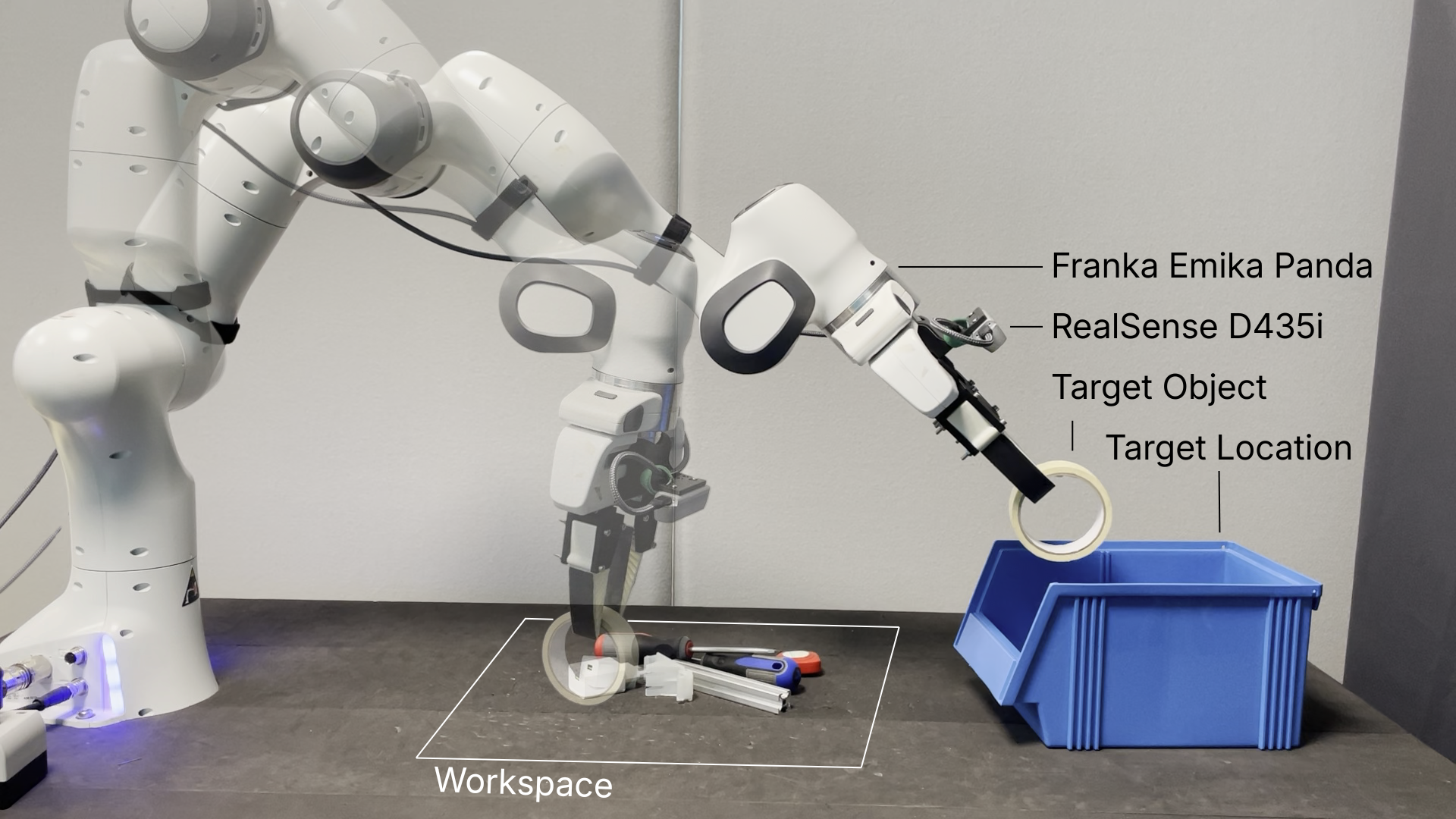}
    \caption{After the offline learning phase, the robot observes the scene with a camera mounted on the robot’s wrist, detects the target object, grasps it, and drops it into the target location. In the presence of clutter, the robot finds a grasping trajectory that avoids the obstacles in the workspace.}
    \label{fig:setup}
    
\end{figure}

\noindent Grasping unknown objects involves finding grasp poses and finger configurations to secure the target object in the gripper. Recent advances in deep learning methods have enabled regressing grasp poses directly from partial point clouds. These methods require real hand-annotated scene data \cite{fang2023anygrasprobustefficientgrasp, fang2025anydexgraspgeneraldexterousgrasping}, human demonstrations \cite{song2020graspingwildlearning6dofclosedloop}, or simulated data \cite{11092339} to train a monolithic model that can infer grasp poses directly from partial views of the scene. Despite their promising results, the performance of these monolithic models tends to degrade whenever there is a domain shift with respect to the training distributions, forcing new data collection and retraining. On the other hand, modular approaches \cite{yan2026rapiddeploymentpipelineautonomous, xiang2026realtosimhighlyclutteredenvironments} combine multiple specialized models to independently accomplish mesh reconstruction, pose estimation, and grasp annotation. Modularity improves interpretability of results and simplifies debugging and use of the system. Foundation models, due to their capacity to generalize to unseen domains, are well-suited candidates to be used in modular grasp architectures. The adoption of foundation models for perception facilitates deployment, reducing the need for training or fine-tuning. However, the grasp synthesis step remains a bottleneck. Zero-shot predictors such as GraspGenX \cite{han2026graspgenxcrossembodiment6dofdiffusionbased} provide impressive speed and generalization capabilities, but we show experimentally that their grasps are of lower quality than grasps found through physics simulation (Table \ref{tab:newqdvsoldqd}). This work proposes a modular approach to grasp unknown objects combining foundation models and quality-diversity (QD) grasp generation. For robotic perception, we employ SAM 3D \cite{sam3dteam2026sam3d3dfyimages} for mesh reconstruction, and we combine the accuracy of SAM-6D \cite{lin2024sam6dsegmentmodelmeets} for pose estimation with the promptable segmentation capabilities of SAM 3 \cite{carion2026sam3segmentconcepts}. 
For grasp generation, we propose QD-Grasp 2, an improved version of the quality-diversity algorithm presented in \cite{huber2024speeding6dofgraspsampling}, which provides high-quality and robust grasp poses. The combination of the proposed specialized modules allows robots to generate grasps for unknown objects in about six minutes. The system was tested on 30 different objects with 20 grasp attempts per object, attaining an overall success rate of $92.8\%$. The experimental setup is illustrated in Fig. \ref{fig:setup}. In this work, we focus on two-finger grippers, although the method can be extended to multi-finger grippers.

\textit{Main contribution:} We propose a modular architecture for grasping unknown objects that goes from a prompt to grasps in about six minutes. The key enabler is QD-Grasp 2, a grasp synthesis algorithm that increases the speed and the grasp quality of the original grasp generation implementation \cite{huber2024speeding6dofgraspsampling}.

\section{System Architecture}
\begin{figure}[h]
    \centering
    \includegraphics[width=0.5\textwidth]{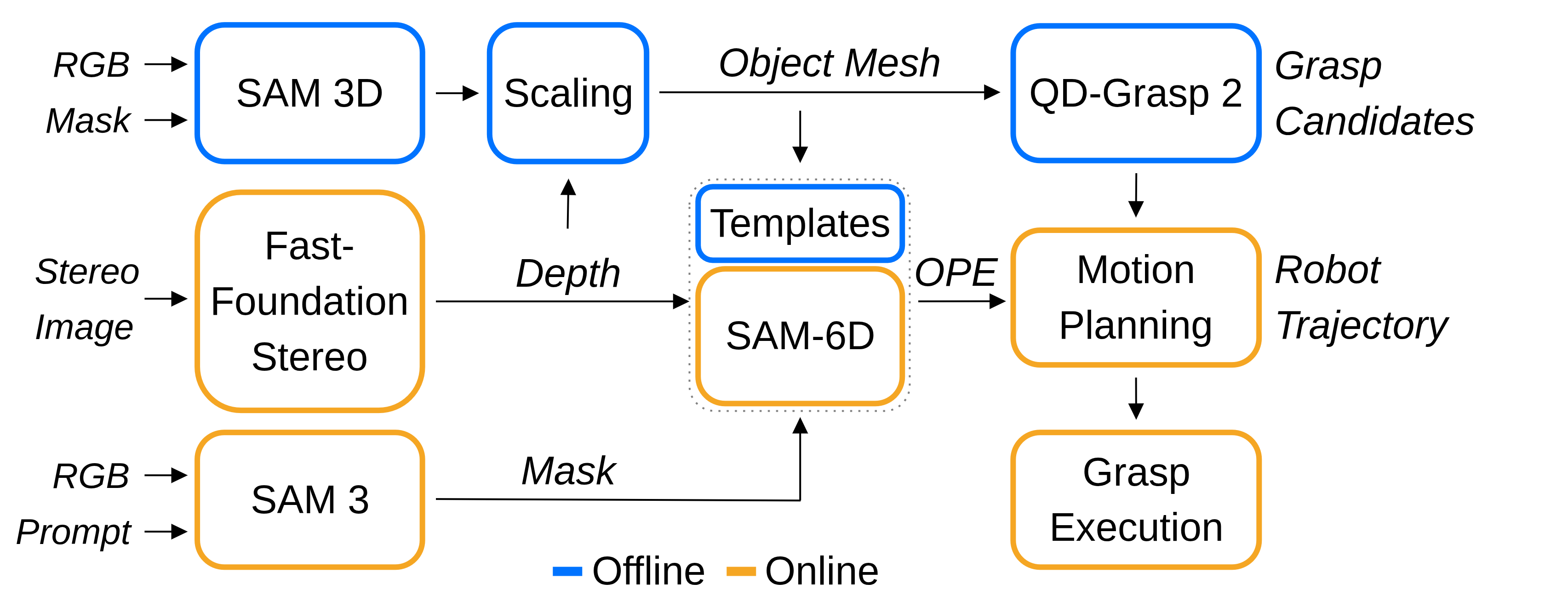}
    \caption{Proposed architecture for grasping unknown objects. The system takes a text prompt and a stereo image pair as input. The RGB image is the left image of the pair. During the offline phase, the novel object is processed by SAM 3D to reconstruct the corresponding mesh, which is scaled using the depth image. Once the object mesh is available, QD-Grasp 2 is launched to generate grasp candidates which are stored in an object-specific archive of possible grasps. Finally, object pose templates are generated offline to perform the coarse pose estimation of SAM-6D. At inference time, Fast-FoundationStereo takes the stereo images to estimate the depth image. SAM 3 segments the target object in the RGB image. SAM-6D is used for object pose estimation (OPE). Lastly, the motion planning module ranks grasp pose candidates, generates robot trajectories, and checks them for collisions with the environment. The resulting robot trajectory is sent to the robot for execution.}
    \label{fig:pipeline}
\end{figure}

\noindent In this section, we introduce the architecture we adopted to grasp unknown objects. Fig. \ref{fig:pipeline} illustrates the different modules and the way in which they are connected.

\subsection{Mesh Reconstruction}
\noindent At the core of our grasping pipeline sits the mesh of the target object. The object’s mesh is used by the pose estimation module and the grasp generation module. The pose estimation module relies on the mesh to render object templates and extract the geometric and visual cues used to estimate the object pose at inference time. The grasp generation module uses the mesh model in simulation to find diverse grasp poses that transfer to the real world reliably. Generative models, such as SAM 3D \cite{sam3dteam2026sam3d3dfyimages}, can reconstruct accurate meshes starting from a single RGB image. In our experiments, we tested the reconstruction and generalization capabilities of SAM 3D on 30 objects of different materials, sizes, and usage domains. After mesh generation, the depth image and the segmentation mask are used to generate the object’s observed point cloud. By comparing the generated mesh with the metric segmented point cloud, the correct scaling factor is computed, and the generated mesh is rescaled. 

\subsection{Object Pose Estimation}

\noindent SAM-6D \cite{lin2024sam6dsegmentmodelmeets} is an open-source pose estimation model that combines an instance segmentation model with a pose estimation model to infer the object’s 6DoF pose. 

\noindent \textbf{Instance Segmentation Module:} The original module of SAM-6D adopts SAM \cite{kirillov2023segment} to generate possible mask candidates, which are then filtered through semantic, geometric, and visual similarities with the CAD model of the target object. In this work, we substitute the original instance segmentation module with SAM 3 \cite{carion2026sam3segmentconcepts}. SAM 3 natively supports segmenting objects based on promptable concepts, avoiding the mechanism of mask proposal generation and mask filtering. Furthermore, SAM 3 is more accurate than its predecessors.

\noindent \textbf{Depth Quality:} Pose estimation accuracy is tightly related to depth quality \cite{yang2021probabilisticmultiviewfusionactive}. The pose estimation module of SAM-6D performs partial-to-partial point matching to infer the object pose, relating the observed point cloud with the object model. Therefore, improving the accuracy of the observed point cloud through the depth image acquisition directly benefits the accuracy of the point matching mechanism. Increasing depth quality can be accomplished by hardware upgrades, e.g., adopting higher-end depth sensors. However, such sensors are bulky and expensive, hindering user adoption. Alternatively, recent works \cite{bartolomei2025stereoanywhererobustzeroshot, wen2025foundationstereozeroshotstereomatching} unify the advantages of monocular depth estimation and stereo matching to improve depth quality without hardware upgrades. Building on this, Tarsi et al. \cite{robotics15100197} adopted deep stereo matching to improve the accuracy of pose estimation. In this work, we leverage Fast-FoundationStereo \cite{wen2026fastfoundationstereorealtimezeroshotstereo} as a deep stereo matching module for its strong zero-shot capabilities and real-time performance. Our object pose estimation (OPE) module is available at 
\href{https://github.com/AleTarsi/ope.git}{https://github.com/AleTarsi/ope.git}.

\subsection{Grasp Generation} 
\noindent Quality-diversity (QD) is a class of evolutionary algorithms that search for behaviorally diverse and high-performing solutions \cite{Bossens_2022}. In the context of grasp synthesis, QD algorithms have been successfully employed in \cite{huber2024speeding6dofgraspsampling, huber2024qdgsetlargescalegrasping, zurbrugg2026dexevolveevolutionaryoptimizationrobust} to generate grasp poses on different robot morphologies. In this work, we propose a revised version of \cite{huber2024speeding6dofgraspsampling} that improves the speed and the success rate of the algorithm, as shown in  Section \ref{exp:grasp_synthesis}. We name this version QD-Grasp 2. In the following, we summarize the key implementation differences.

\noindent \textbf{GPU-parallelization:} The code implementation was ported to PyTorch, adopting Genesis World as the simulation environment to parallelize the grasp synthesis computation.

\noindent \textbf{Finger Configuration:} Generated grasp poses now include the finger configuration. This lets users control the hand more precisely and check whether a grasp was successful by comparing the expected grasp configuration with the real one. With this information, it is also possible to approach the object in a pre-grasp configuration.

\begin{figure}[h]
  \centering
  \includegraphics[width=0.32\columnwidth]{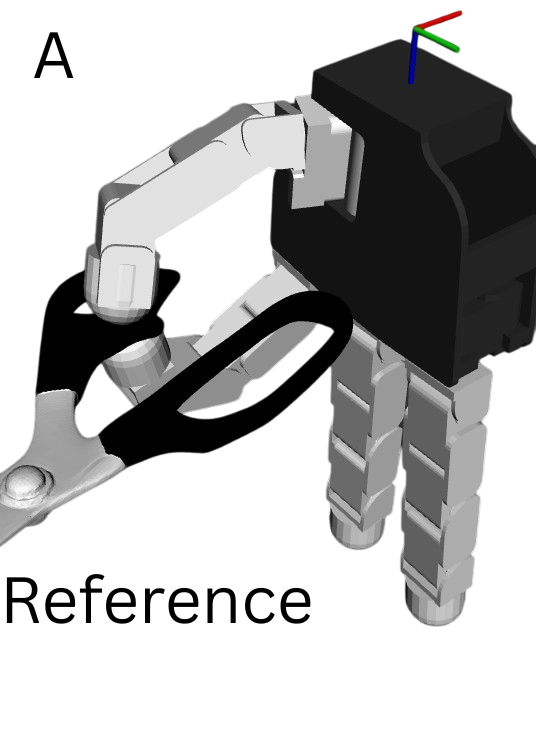}%
  \hfill
  \includegraphics[width=0.32\columnwidth]{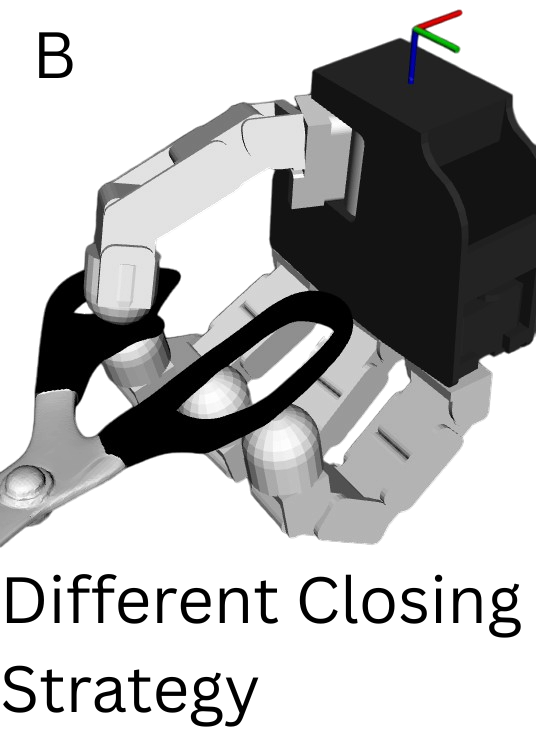}
  \hfill
  \includegraphics[width=0.32\columnwidth]{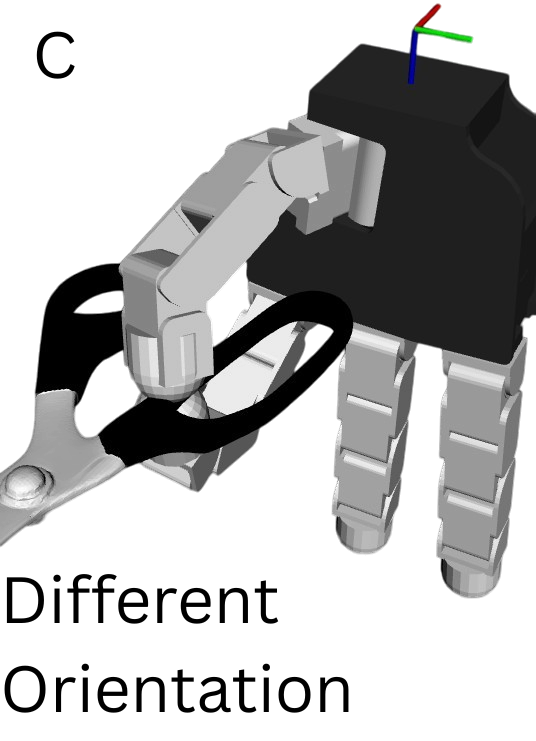}%
  
  \caption{From left to right, the grasps A, B, and C differ in closing strategy $s_i$ and in the orientation $q_i$ of the end effector. Due to the newly introduced definition of the behavior descriptor, QD-Grasp 2 treats these three grasps as distinct.}
  \label{fig:grasps}
\end{figure}

\noindent \textbf{Behavior Descriptor:} In QD algorithms, the behavior descriptor ($\mathcal{B}$) characterizes each generated solution. If two generated solutions have the same ``behavior'', only the one with the highest performance is retained. In \cite{huber2024speeding6dofgraspsampling}, $\mathcal{B}$ contains only the 3D position $t \in \mathbb{R}^3$ of the wrist. To prevent distinct grasp poses from collapsing into the same descriptor, as illustrated in Fig. \ref{fig:grasps}, we propose also differentiating grasps by grasp orientation and end-effector closing strategy. A closing strategy $s_i$ is defined as the way the end-effector joints are coupled during the closing motion, as described in \cite{Santello10105}. To avoid increasing the dimensionality of the behavior descriptor, we define the volume in which grasp poses can be found based on the object and end-effector dimensions. Then, we discretize positions and orientations of this volume into bins, and assign each candidate one integer index for its 3D position $t_{i}$, and one for its 3D orientation $q_{i}$. The proposed behavior descriptor becomes: 

\begin{equation}
    \mathcal{B}= \begin{pmatrix} t_i , q_i, s_i \end{pmatrix} \in \mathbb{Z}_+^3
\end{equation}

\noindent \textbf{Best Candidate Selection:} During the mutation phase of the grasp candidates, instead of evaluating only mutations of the successful grasp candidates, we include random samples at each generation. As demonstrated in  \cite{kappel2026qdtrajexplorationdiversetrajectory}, this maintains a higher level of diversity.

\noindent Source code for QD-Grasp 2 is available at \href{https://github.com/AleTarsi/qdgrasp2.git}{https://github.com/AleTarsi/qdgrasp2.git}.

\subsection{Motion Planning}




\noindent Similarly to \cite{robotics15100197}, grasp candidates are ranked online based on heuristics that score the end-effector alignment with respect to the table. The system generates grasping trajectories and checks each candidate for collisions until a collision-free trajectory is found. The resulting trajectory is then executed in open loop. Collisions are estimated and prevented using the point cloud of the perceived scene and the OctoMap in MoveIt 2. Source code is available at \href{https://github.com/AleTarsi/motion_planning.git}{https://github.com/AleTarsi/motion\_planning.git}.

\section{Experiments}
\noindent In this section, we present the experiments we performed to validate the proposed architecture.

\subsection{Grasp Synthesis Module}
\label{exp:grasp_synthesis}
\noindent QD-Grasp 2 builds on \cite{huber2024speeding6dofgraspsampling}, with a few differences in the implementation details. In this section, we aim to compare the performance of QD-Grasp 2 with its predecessor QD-Grasp, but also with GraspGenX \cite{han2026graspgenxcrossembodiment6dofdiffusionbased}, a zero-shot model that can regress grasp poses for any object and for any end-effector morphology. For the comparison, we adopt the DexGraspBench benchmark proposed in \cite{chen2025bodexscalableefficientrobotic}, extending it to include the Franka Hand as an end effector. The benchmark uses MuJoCo for contact simulation. We report the grasp quality metric, defined as the fraction of predicted grasps that hold the object stably under external disturbance forces applied from multiple directions, i.e., the object's displacement stays below a threshold during the test. In addition to the grasp quality, we measure grasp diversity adopting the entropy formulation presented in \cite{zurbrgg2025graspqpdifferentiableoptimizationforce}. For QD-based grasp generation, we set a time budget per object of 2 hours for QD-Grasp and 2 minutes for QD-Grasp 2. For GraspGenX generation, we tested the performance by generating 5000 grasp poses and keeping the best 100. This configuration was chosen because we observed that further increasing the number of generated grasps only caused the best 100 candidates to collapse onto similar grasps, reducing diversity so that only a subset of possible grasps was evaluated. All results are reported as the mean of the performance on five randomly selected objects (IDs 06, 16, 19, 20, 21, according to Table \ref{tab:results}). DexGraspBench requires a finger configuration, but QD-Grasp and GraspGenX output only the wrist pose. For these methods, the finger configuration was found by starting from a fully open finger position and then closing at constant force until the fingers came into contact with the object. Results are reported in Table \ref{tab:newqdvsoldqd}. 

\begin{table}[h]
\centering
\caption{Comparison of grasp generation algorithms. }
\label{tab:newqdvsoldqd}
\begin{tabular}{@{}lccc@{}}
\toprule
Method  & Grasp Quality ($\uparrow$) & Diversity ($\uparrow$) & Time ($\downarrow$) \\ \midrule
GraspGenX  & 	0.820	           & 	0.561                 & \textbf{2.9}             \\
QD-Grasp & 0.872            & 	0.519                 & 7209.8              \\
\textbf{QD-Grasp 2}    & \textbf{0.976}           & \textbf{0.709}                 & 117.2               \\ \bottomrule
\end{tabular}
\vspace{2pt}
\begin{tablenotes}
\item The grasp quality is defined as the success rate in simulation in the DexGraspBench. The diversity is defined as entropy as proposed in \cite{zurbrgg2025graspqpdifferentiableoptimizationforce}. Time is the time  to generate the grasp archive.
\end{tablenotes}
\end{table}

\noindent Among the simulation-based methods, QD-Grasp 2 is faster than QD-Grasp. However, the diffusion-based generation presented in GraspGenX is the fastest method. In terms of diversity, the diffusion model performs slightly better than QD-Grasp, but worse than the proposed method, QD-Grasp 2, suggesting the effectiveness of the best candidate selection strategy. In terms of grasp quality, QD-Grasp 2 offers better performance on the five objects. In particular, we noticed that GraspGenX performance is object-dependent, and most of the failures come from the rim of the mug and from the earmuffs, which have more complex geometries. For simpler geometries, GraspGenX is faster and generates grasps of comparable quality with respect to QD-based generation. However, its performance degrades for uncommon object geometries, which can lead to grasp failures when grasping unknown objects.

\subsection{Time to First Grasp}
\noindent The offline phase to learn to grasp unknown objects includes the mesh generation, the grasp synthesis, and the generation of the visual templates for the pose estimation module. These offline steps are represented in blue in Fig. \ref{fig:pipeline}. At inference time, the architecture relies on the outputs generated in this phase to grasp the objects. This offline phase is object-specific and robot-specific, meaning that for every new object the mesh needs to be reconstructed, and the grasp candidates need to be regenerated according to the end-effector morphology. In Table \ref{tab:timing}, the time to complete those steps is reported as the average and standard deviation of the time measured for the 30 different objects. 

\begin{table}[h]
\centering
\caption{Offline generation time per module.}
\label{tab:timing}
\begin{tabular}{lc}
\toprule
Module & Time (s) \\
\midrule
Mesh Reconstruction & $215.8 \mypm 89.5$ \\
Grasp Synthesis      & $97.5 \mypm 35.0$ \\
Template Generation & $52.9 \mypm 7.3$ \\
\midrule
\textbf{Total}      & $\mathbf{366.2 \mypm 96.3}$ \\
\bottomrule
\end{tabular}
\vspace{2pt}
\begin{tablenotes}
\item The table reports the mean time and the standard deviation in seconds.
\end{tablenotes}
\end{table}

\noindent Despite the limited computational capabilities of the GPU used in the experiments, the system takes about six minutes to learn to grasp a novel object. These times are hardware-dependent and would decrease with a more powerful GPU.

\subsection{Grasp Success Rate}

\begin{figure*}[t]
  \centering
  \includegraphics[width=\columnwidth]{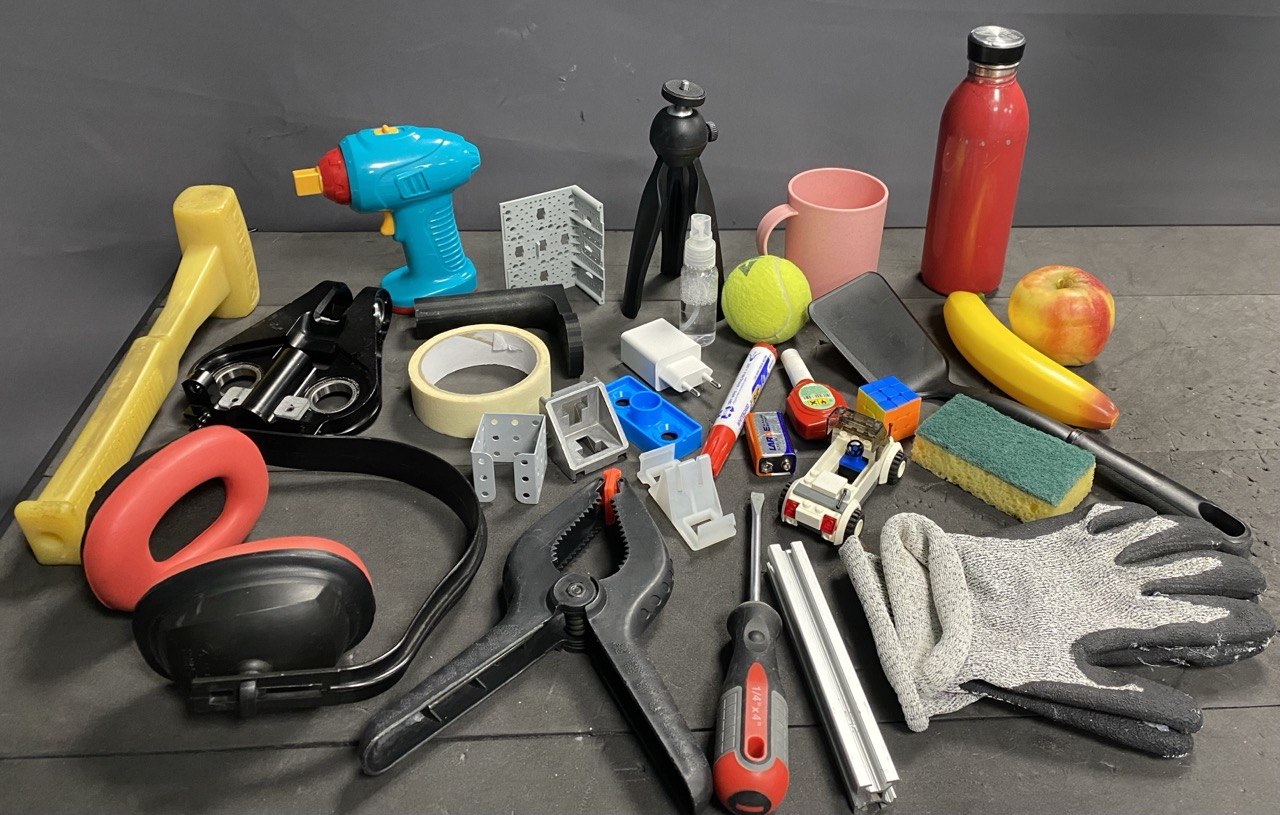}%
  \hspace{0.1mm} \includegraphics[width=\columnwidth]{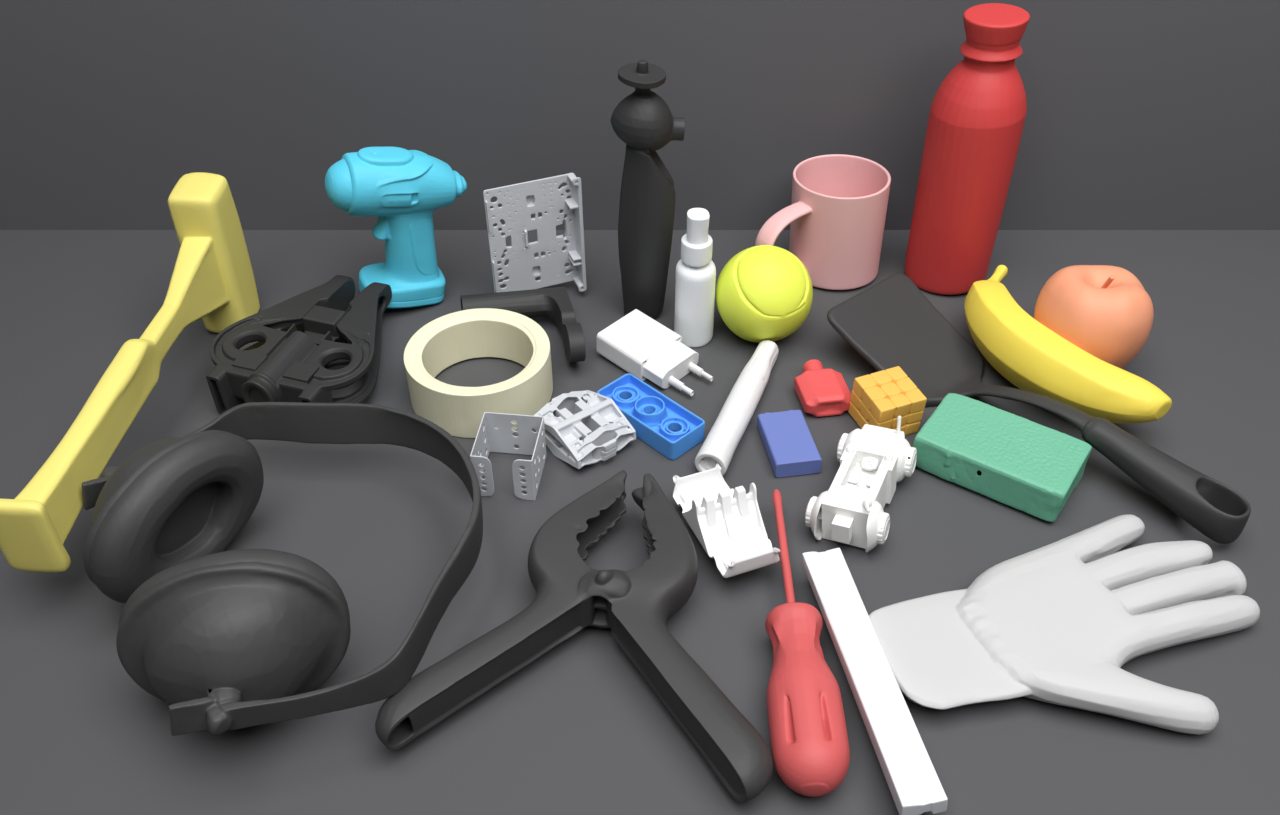}
  
  \caption{Left: the 30 objects used in the grasping experiments. Right: rendering of the estimated object meshes.}
  \label{fig:objects}
\end{figure*}

\noindent To test the performance of the proposed method, we conducted grasping tests on 30 different objects. The 30 objects selected for the experiment and the corresponding estimated meshes are shown in Fig. \ref{fig:objects}. For each object, we performed 20 grasp attempts, placing the object in a random pose on a table without clutter. The Success Rate (SR) is defined as the ratio between the number of times in which the object was grasped and released at the target location and the total number of attempts. The hardware used is listed below, and the results are reported in Table \ref{tab:results}.

\begin{itemize}
    \item[$\cdot$] \textbf{Processors:} Intel i7-13850HX, NVIDIA RTX 3500 Ada.
    \item[$\cdot$] \textbf{Robotic Arm:} Franka Emika Panda.
    \item[$\cdot$] \textbf{Camera:} Intel RealSense D435i.
    \item[$\cdot$] \textbf{End-effector:} Franka Hand. For smaller objects, where a more precise grasp was required, its default fingers were replaced with UMI fingers \cite{chi2024universalmanipulationinterfaceinthewild}. The default fingers were kept for the heavier objects marked with $\dagger$ in Table \ref{tab:results}.
\end{itemize}

\begin{table}[h]
\centering
\caption{Grasp Results on 30 objects. }
\label{tab:results}
\begin{tabular}{@{}lclcc@{}}
\toprule
ID - Description     & SR & \multicolumn{2}{l}{ID - Description}          & SR      \\ \midrule
00 - Tape            & 20/20      & \multicolumn{2}{l}{15 - Battery}              & 20/20           \\
01 - Blue 3-Hole Part & 20/20      & \multicolumn{2}{l}{16 - Banana}               & 20/20           \\
02 - White Clip      & 19/20      & \multicolumn{2}{l}{17 - Red Bottle}           & 20/20           \\
03 - Marker          & 16/20      & \multicolumn{2}{l}{18 - Apple}                & 17/20           \\
04 - Lego Part       & 19/20      & \multicolumn{2}{l}{19 - Transp. Bottle}       & 19/20           \\
05 - Clamp           & 19/20      & \multicolumn{2}{l}{20 - Earmuffs$^\dagger$}   & 19/20           \\
06 - Screwdriver     & 20/20      & \multicolumn{2}{l}{21 - Mug}        & 15/20           \\
07 - Glue Tube       & 18/20      & \multicolumn{2}{l}{22 - Mech. Part$^\dagger$} & 18/20           \\
08 - Charger         & 19/20      & \multicolumn{2}{l}{23 - Alum. Bracket}        & 20/20           \\
09 - Toy Car         & 19/20      & \multicolumn{2}{l}{24 - Alum. Bar}            & 20/20           \\
10 - Black L-Shaped Part   & 20/20      & \multicolumn{2}{l}{25 - Hammer$^\dagger$}     & 16/20           \\
11 - Rubik's Cube      & 17/20      & \multicolumn{2}{l}{26 - Sponge}               & 19/20           \\
12 - Power Drill      & 19/20      & \multicolumn{2}{l}{27 - U-Shaped Part}        & 17/20           \\
13 - Tripod         & 19/20      & \multicolumn{2}{l}{28 - Spatula}              & 17/20           \\
14 - Tennis Ball     & 20/20      & \multicolumn{2}{l}{29 - Glove$^\dagger$}                & 16/20       \\ \midrule
\multicolumn{3}{c}{Metric}                             & Score                    & Score {[}\%{]}  \\ \midrule
\multicolumn{3}{l}{Number of Objects Learned to Grasp} & 30/30                    & \textbf{100.0\%} \\
\multicolumn{3}{l}{SR on All Objects}        & 557/600                  & \textbf{92.8\%} \\ \bottomrule
\end{tabular}
\vspace{2pt}
\begin{tablenotes}
\item Objects are tested with UMI fingers unless marked with $^\dagger$. Objects \\ marked with $^\dagger$ are tested with the default Franka Hand fingers.
\end{tablenotes}
\end{table}

\noindent Experimental results show that the proposed approach can learn to grasp unknown objects with an overall success rate of $92.8 \%$, and a mean picks per hour (MPPH) of 110 objects, which we did not optimize in this work. The real-world experiments also revealed failure cases that point to possible future improvements. As expected, the end effector affects the success rate. The soft UMI fingers struggle with heavy objects, but are more capable of grasping smaller objects mainly due to the thin structure at the tip of the fingers. The contact pads of the Franka Hand are too bulky to grasp small objects. However, for the glove (ID: 29), the thin structure of the UMI fingers prevented the algorithm from finding grasp candidates stable under external forces. Therefore, the default fingers were used for that object. Most failures on the mug (ID: 21) occurred when it was lying on its side and was observed from above. In this case, the rim may be detected on the wrong side. A poor estimation of the inertial properties used in simulation can degrade the success rate, e.g., with the hammer (ID: 25). The shape of the contact surface affects grasp performance, e.g., the circular cross-section of the marker (ID: 03). Other errors are due to geometric mismatch between the estimated mesh and the real object, e.g., the curvature of the spatula handle (ID: 28) and of the mug handle (ID: 21) does not match that of the real object. However, a poor mesh estimate can still transfer well to the real object in certain cases. The aluminum bracket (ID: 23), despite the difference between the real object and the estimated mesh, yielded successful grasps. The system achieved a success rate of $92.8\%$ and learned to grasp all 30 objects on which it was tested.


\section{Limitations}
\label{sec:limitation}
\noindent In this section, we discuss limitations and possible future directions to improve the system performance. 



\noindent \textbf{Mesh Quality.} The pose estimation module is robust to small errors in the mesh reconstruction, matching the estimated object’s mesh to the observed point cloud even in the presence of mesh differences. However, when the mesh contains hallucinated geometry, is poorly estimated, or differs even slightly in curvature, the generated grasps do not transfer to the real object, resulting in a grasping failure. A possible way to ease the problem is to construct an evaluation mesh with a feed-forward non-generative method, such as VGGT-$\Omega$ \cite{wang2026vggtomega}, and discard grasp poses where the reconstructed mesh and the evaluation mesh differ too much. 


\noindent \textbf{Open-Loop Execution.} The grasping trajectory is executed in open loop. Once the pose estimation and the grasp selection are performed, the system executes the grasping trajectory without feedback. Future work could add continuous visual feedback to increase the success rate.

\noindent \textbf{Object Detection.} The text-prompting capabilities of SAM 3 are not always sufficient to select the target object. For some objects, a more generic prompt was needed to help the segmentation. For instance, the black clamp object (ID: 05) was segmented with the prompt ``black object'', because the prompt ``clamp'' was not sufficient to segment the part. A vision-language model (VLM) can support object detection and be added to the architecture to improve the robustness of target object segmentation.

\section{Conclusion}
\noindent We presented an architecture for grasping unknown objects with a success rate of $92.8\%$ on 30 different objects. QD-Grasp 2 enables fast generation of high-quality grasp poses in only 2 minutes, improving the grasp generation baseline \cite{huber2024speeding6dofgraspsampling}. We also discussed its limitations and possible improvements. Preliminary results suggest that the architecture extends to multi-finger hands.

\section{Acknowledgment}
\noindent This project has received funding from the European Union's Horizon Europe Framework Programme under grant agreements No. 101070596
(euROBIN), and No. 101070381 (PILLAR-Robots). This work was also supported by the French Agence Nationale de la Recherche (Tactile, ANR-25-CE33-2325).

\bibliographystyle{IEEEtran}
\bibliography{references}

\end{document}